\documentclass[pdflatex]{sn-jnl}
\ifdefined\pdfminorversion\pdfminorversion=7\relax\fi

\usepackage[numbers,sort&compress]{natbib}
\usepackage{graphicx}
\usepackage{amsmath,amssymb,amsfonts}
\usepackage[section]{placeins}

\newcommand{\Gr}{\mathcal{G}_r}
\newcommand{\Vr}{\mathcal{V}_r}
\newcommand{\Er}{\mathcal{E}_r}
\newcommand{\Ht}{h_t}
\newcommand{\Hr}{\mathbf{H}_r}
\newcommand{\Zc}{\mathbf{Z}_r^c}
\newcommand{\zg}{z_r^g}
\newcommand{\Mr}{M_r}
\newcommand{\aint}{a_t^{\mathrm{int}}}
\newcommand{\apred}{\hat{a}_t^{\mathrm{int}}}
\newcommand{\astar}{a_t^{\mathrm{int},\star}}
\newcommand{\atilde}{\tilde{a}_t^{\mathrm{int}}}
\newcommand{\ut}{u_t}
\newcommand{\st}{s_t^{(r)}}
\newcommand{\Dbody}{\mathcal{D}_{\mathrm{body}}}
\newcommand{\Dact}{\mathcal{D}_{\mathrm{act}}}

\title[EmbodiX]{EmbodiX: Robot morphology bridges task intent and robot-native action for embodied intelligence}
\makeatletter
\let\papertitle\@title
\makeatother
\newcommand{\paperkeywords}{physical AI, embodied intelligence, robot foundation policies, embodiment learning}
\hypersetup{
  pdftitle={\papertitle},
  pdfauthor={Yunpeng Wang, Yichao Cao, Zhongze Wu, Yi Chen, Ming Zeng, Keke Huang, Hongyan Xu, Xi Lin, Haifeng Li, Kehua Guo, Shan You, Chang Xu, Xiu Su},
  pdfsubject={EmbodiX},
  bookmarksdepth=2,
  pdfkeywords={\paperkeywords}
}

\begin{document}

\author{Yunpeng Wang\textsuperscript{1,\textdagger}, Yichao Cao\textsuperscript{1,\textdagger},
  Zhongze Wu\textsuperscript{1,\textdagger}, Yi Chen\textsuperscript{2,\textdagger},\\
  Ming Zeng\textsuperscript{3}, Keke Huang\textsuperscript{4}, Hongyan Xu\textsuperscript{1},
  Xi Lin\textsuperscript{5,*}, Haifeng Li\textsuperscript{1,*},\\
  Kehua Guo\textsuperscript{1}, Shan You\textsuperscript{6}, Chang Xu\textsuperscript{7},
  Xiu Su\textsuperscript{1,*}}

\abstract{A policy trained on one robot often needs new demonstrations when the arm or gripper changes. We introduce EmbodiX, to our knowledge the first framework enabling zero-shot control of unseen robot embodiments through large-scale morphology-representation pretraining. We also develop EmbodiVerse-110K, the first large-scale robot-morphology dataset purpose-built for cross-embodiment generalization, comprising 110,602 traceable configurations. EmbodiX converts standard robot descriptions into reusable representations, translating shared task intent into body-feasible, robot-native actions without target-body demonstrations or parameter updates. Across 16 backbone--action-head combinations, performance improves across data regimes, with larger gains when target-body data are scarce or absent. Zero-shot success rises from 8.1\% to 44.8\% in six-to-seven-degree-of-freedom end-effector-space transfer and from 11.6\% to 38.5\% across 36 unseen arm--gripper combinations. These results show that a policy can use a description of the target robot to adapt its actions to a different arm or gripper.}

\vspace*{-40pt}
\noindent\makebox[\linewidth][c]{%
\begin{minipage}{\dimexpr\linewidth+48pt\relax}
\fontencoding{T1}\fontfamily{lmr}\selectfont
{\centering
{\fontsize{17}{20}\fontseries{bx}\selectfont\papertitle\par}
\vspace{7pt}
{\renewcommand{\Authorfont}{\fontsize{10.5}{14}\selectfont}\artauthors\par}
\vspace{5pt}
{\fontsize{8}{10.7}\selectfont
\textsuperscript{1}School of Artificial Intelligence, Central South University, Changsha, China\\
\textsuperscript{2}Department of Industrial Engineering and Decision Analytics,\\
The Hong Kong University of Science and Technology, Hong Kong, China\\
\textsuperscript{3}School of Electrical and Information Engineering, Tianjin University, Tianjin, China\\
\textsuperscript{4}School of Automation, Central South University, Changsha, China\\
\textsuperscript{5}School of Computer Science, Shanghai Jiao Tong University, Shanghai, China\\
\textsuperscript{6}Ace Robotics, Shanghai, China\\
\textsuperscript{7}School of Computer Science, The University of Sydney, Sydney, NSW, Australia\par}
\vspace{2pt}
{\fontsize{7.8}{10.3}\selectfont
\textsuperscript{\textdagger} These authors contributed equally.\\
\textsuperscript{*} Correspondence:
\href{mailto:linxi234@sjtu.edu.cn}{\textcolor{black}{linxi234@sjtu.edu.cn}},
\href{mailto:lihaifeng@csu.edu.cn}{\textcolor{black}{lihaifeng@csu.edu.cn}},
\href{mailto:xiusu1994@csu.edu.cn}{\textcolor{black}{xiusu1994@csu.edu.cn}}\par}
\vspace{17pt}
{\fontsize{9}{11}\fontseries{bx}\selectfont Abstract\par}
}\par\vspace{4pt}
{\lefthyphenmin=2\righthyphenmin=3\doublehyphendemerits=10000
\finalhyphendemerits=5000\tolerance=200\emergencystretch=1em
\fontsize{9.5}{12}\selectfont\noindent
\renewcommand{\abstractfont}{}
\def\abstracthead*#1{}
\printabstract}
\vspace{4pt}
{\fontsize{8.5}{10.5}\selectfont\noindent{\fontseries{bx}\selectfont Keywords:} \paperkeywords\par}
\end{minipage}}\par\vspace{12pt}

\section{Introduction}
Two robots can carry out the same task using different joints, sensors and control interfaces. Open X-Embodiment spans 22 robot platforms \cite{o2024open}, and a more recent pretraining corpus contains over 35,000 hours of interaction data from 30 embodiments \cite{beingh052026}. Even at this scale, collecting demonstrations for every combination of arm, gripper and mobile base is difficult. This makes transfer across robot bodies a central problem for robot learning \cite{dasari2020robonet,walke2023bridgedatav2,gupta2021embodied}.

\newpage
\noindent
Vision--language--action (VLA) models combine task understanding and action generation \cite{driess2023palme,zitkovich2023rt,brohan2023rt1,jang2022bcz}, and open VLA models have been trained on multiple tasks and robot datasets \cite{kim2025openvla,robovlms}. Predictive world models anticipate future states \cite{Ha2018WorldM,Agarwal2025CosmosWF}, and world--action models use those predictions to generate actions \cite{cen2025worldvla,assran2025vjepa2}. A model may recognise a task in a new scene yet still generate commands specific to the joints, end effector and control interface used in training. Deploying it on another robot often requires fresh demonstrations and additional training. The cost recurs each time the hardware changes.

\begin{figure*}[t]
  \centering
  \includegraphics[width=\linewidth,height=0.84\textheight,keepaspectratio]{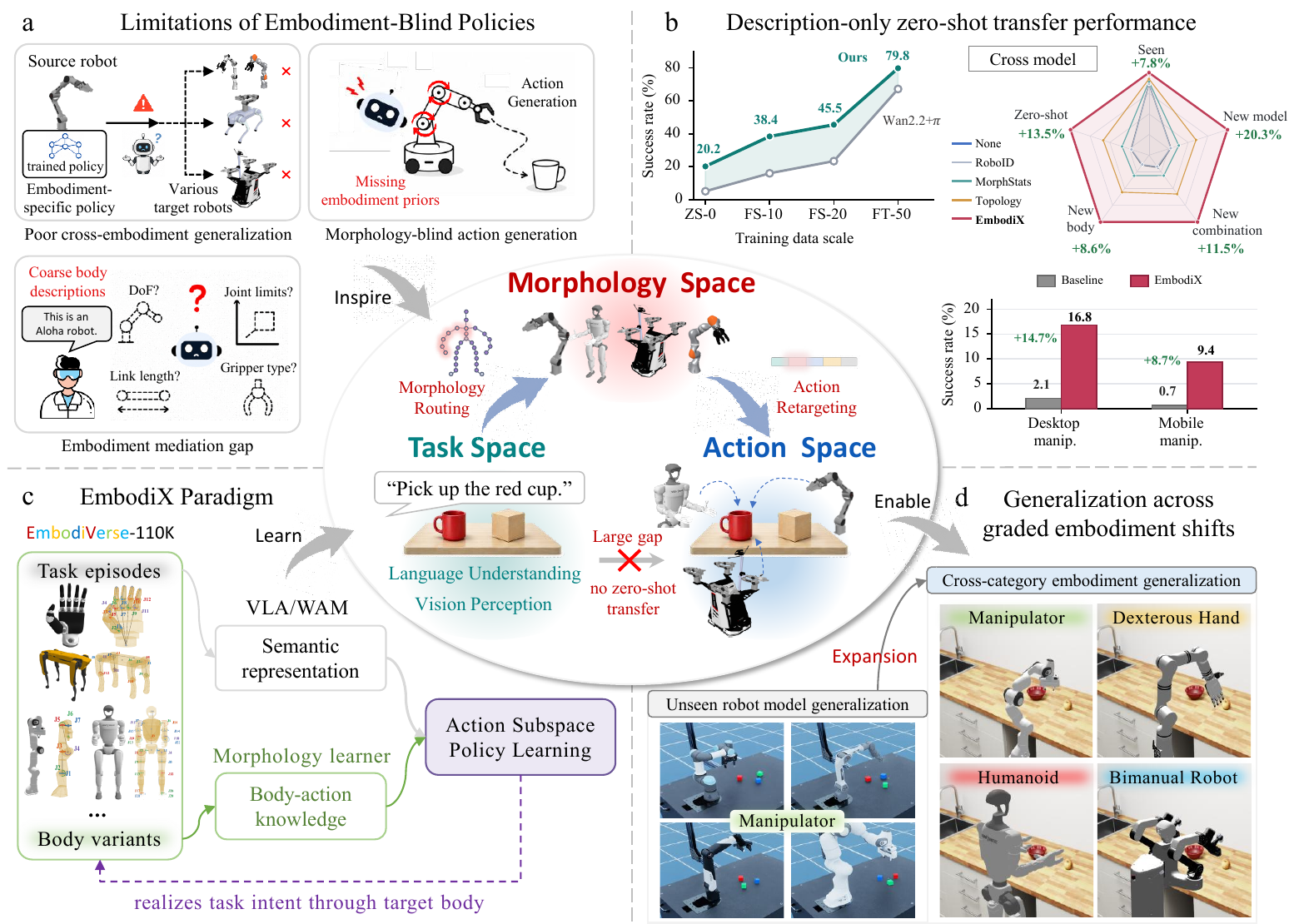}
  \vspace{0.45em}
    \caption{
  \textbf{Overview of EmbodiX and description-only cross-embodiment transfer.}
  \textbf{a,} Limitations of embodiment-blind policies. A policy trained on one body does not directly specify action on structurally different target robots, morphology-blind action generation omits body constraints and coarse body descriptions do not expose the information required for control.
  \textbf{b,} Description-only transfer across target-body data scales (left), seen and held-out morphology settings (top right), and desktop and mobile manipulation (bottom right). Curves show EmbodiX and its matched baseline; the radar plot compares no body input, RobotID, hand-crafted morphology statistics, graph topology and EmbodiX; bars show matched gains.
  \textbf{c,} EmbodiX learning paradigm. EmbodiVerse-110K supplies body variants for morphology learning and source-body task episodes train the VLA or world--action model. Learned body--action knowledge routes shared task intent through Morphology Space and retargets it into robot-native action.
  \textbf{d,} Representative generalisation settings, including held-out manipulator models and cross-category transfer to dexterous hands, humanoids and bimanual robots.
  }
  \label{fig:fig1}
\end{figure*}

Current robot foundation policies typically interpret language and visual observations in a semantic task space, but realise the inferred intent directly in a robot-specific action space. Because these two spaces are connected without an explicit representation of the executing body, task reasoning and action generation remain tightly entangled with the embodiment on which the policy was trained. As illustrated in Fig.~\ref{fig:fig1}a, this formulation leads to three limitations. First, a policy trained on a source robot generally cannot transfer its action-generation capability directly to a target robot with a different physical structure. Second, describing the target robot by its name, identifier or a coarse textual summary provides little information about its kinematic topology, joint limits, reachable workspace or end-effector capabilities. Third, without actionable knowledge of the target morphology, the policy lacks a principled basis for translating a valid task decision into feasible robot-native motions and contacts. The resulting failure therefore lies not necessarily in understanding the task, but in realising the same intent through a different physical embodiment.

Existing approaches have attempted to reduce this embodiment dependence by normalising the interface between heterogeneous robots. Some methods align experience across a limited set of embodiments through shared action spaces \cite{zheng2025x}, reusable motion motifs \cite{motif2026}, action priors \cite{actionprior2026}, or dedicated action heads \cite{xdiffvla2026,zhao2023aloha,chi2025diffusion}. Others express low-level actions in language \cite{zha2026lap}, standardise demonstration collection through embodiment-agnostic interfaces \cite{liu2026rdt2,mandlekar2022robomimic}, or suppress end-effector appearance to reduce embodiment-specific visual cues \cite{piseno2026cloak}. Structure-aware approaches condition policies on morphology \cite{butterfield2024mihgnn,luo2025gcnt,morphologytransformer2026,hao2024heteromorpheus,xmorph2026,wang2018nervenet,huang2020sharedmodular,
xiong2023modumorph,xiong2024hyperdistill} or separate kinematics from interaction \cite{wang2026kite}. These strategies improve compatibility across known robots, but remain coarse approximations to embodiment understanding: interface normalisation does not, by itself, specify how a held-out body should physically realise a shared task intent, whereas morphology-aware policies are typically tied to a particular architecture or learned with target-body data. What is still missing is a reusable morphology condition, derived from a standard robot description, that exposes action-relevant structure and can guide different foundation backbones and action generators without target-body demonstrations, target-specific parameter updates, or action-decoder retraining.

\clearpage

To learn actionable morphology representations at scale, we developed EmbodiVerse-110K, a large-scale cross-embodiment dataset built from standard robot descriptions (Fig.~\ref{fig:fig1}c). It contains 602 parsed real robot descriptions, 10,000 topology-preserving compositions and 100,000 physically bounded structural variants, yielding 110,602 traceable configurations. Each configuration retains motion-chain topology, joint types and axes, relative geometry, operating limits and semantic endpoints. More than 1.62 million typed adjacent-axis relations and approximately 693,000 labelled endpoints describe how neighbouring joints move and where contact, support or manipulation can occur. EmbodiVerse-110K supports a two-stage learning protocol. In the first stage, all 110,602 configurations pretrain the morphology encoder to learn global and chain-level body representations. In the second stage, demonstrations from selected source robots train task-conditioned action generation, while target robot models and component configurations are held out for zero-shot evaluation.

Building on EmbodiVerse-110K, we introduce EmbodiX, a unified framework for morphology understanding and action adaptation that inserts Morphology Space between Task Space and Action Space (Fig.~\ref{fig:fig1}c and Fig.~\ref{fig:fig2}a). EmbodiX converts a standard robot description into an actionable morphology representation (Fig.~\ref{fig:fig2}b--d) and uses it to condition a unified embodiment-agnostic intent-action space. Task-to-chain morphology routing directs shared intent through the motion chains relevant to the current robot, while capability-bounded retargeting converts that intent into body-feasible, robot-native actions. This organisation preserves transferable visual--language task reasoning while changing the physical realisation required by the body. Through StarVLA \cite{community2026starvla}, the same morphology condition can be coupled with different multimodal or world-model backbones and action generators. At inference, an unseen target contributes only its standard description and current state, without target-body demonstrations, target-specific parameter updates or action-decoder retraining.

We instantiate EmbodiX with four foundation backbones---Qwen3-VL \cite{bai2025qwen3vl}, Cosmos-Reason2 \cite{nvidia2025cosmosreason2}, Cosmos-Predict2 \cite{nvidia2025cosmospredict2} and Wan2.2 \cite{wanteam2025wan22}---and four action generators---FAST \cite{Pertsch2025FASTEA}, OFT \cite{kim2025oft}, $\pi$ \cite{Black20240AV,Intelligence202505AV} and GR00T \cite{bjorck2025gr00t}---to test whether morphology conditioning generalises across policy architectures. Across the resulting 16 StarVLA architectures and five target-body data regimes, EmbodiX improves 77 of 80 matched comparisons, with its largest gains when target-body data are scarce or absent (Fig.~\ref{fig:fig1}b). Using standard descriptions alone, EmbodiX transfers task intent to held-out robots across six axes of morphological variation, spanning kinematic structure, end effectors and whole-body configuration (Fig.~\ref{fig:fig1}d). It raises zero-shot success from 8.1\% to 44.8\% in 6-to-7-DoF end-effector-space transfer and from 11.6\% to 38.5\% across 36 combinations of seen arms with unseen gripper classes. Together, these results establish robot morphology as a scalable physical interface, enabling foundation policies to realise shared task intent as robot-native action across unseen and reconfigurable robots without target-body demonstrations or parameter updates.

\section{Results}
\subsection{Large-scale cross-embodiment benchmark:
EmbodiVerse-110K}

\begin{figure*}[!ht]
  \centering
  \includegraphics[width=\linewidth,height=0.82\textheight,keepaspectratio]{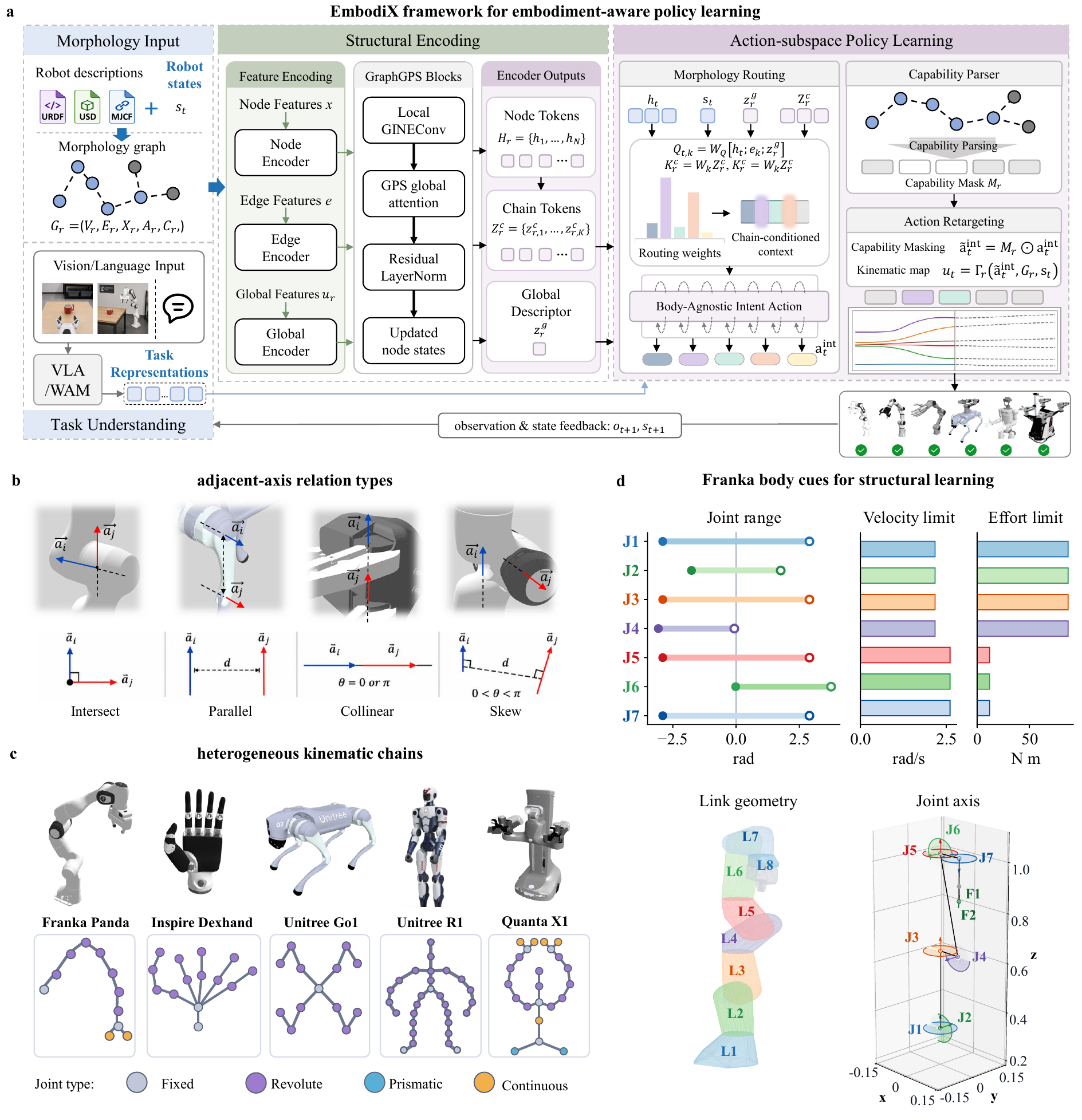}
  \vspace{0.45em}
    \caption{
      \textbf{EmbodiX framework for morphology-aware policy learning.}
      \textbf{a,} Framework overview. Standard robot descriptions and current state are converted into a typed morphology graph. Node, edge and global encoders followed by GraphGPS blocks produce node, chain and global body tokens. Morphology routing connects task representations to relevant chains; capability parsing and action retargeting then map body-agnostic intent actions to robot-native commands under observation and state feedback.
      \textbf{b,} Intersecting, parallel, collinear and skew adjacent-axis relations used to encode local kinematic geometry.
      \textbf{c,} Representative heterogeneous kinematic chains and their graph representations. Node colours denote fixed, revolute, prismatic and continuous joints.
      \textbf{d,} Action-relevant body cues for a Franka Panda arm, including joint range, velocity and effort limits, link geometry and joint axes.
      }
  \label{fig:fig2}
\end{figure*}

We constructed EmbodiVerse-110K, a large-scale benchmark and learning environment for morphology representation learning and cross-embodiment action adaptation. It comprises two complementary components: a structured corpus of \(110{,}602\) robot embodiments for learning transferable morphology representations, and a diverse suite of cross-embodiment tasks for evaluating how such representations support action generation. The morphology corpus captures fine-grained and comprehensive body structure, including kinematic topology, joint types and limits, local geometry, motion constraints, and semantic endpoints. These action-relevant structural cues support reasoning about reachability, motion routing, contact formation, and body support, with semantic endpoints identifying functional sites such as fingertips, grippers, feet, sensors, and tool mounts. In particular, we explicitly characterize adjacent joint-axis relations as intersecting, parallel, collinear, or skew, thereby encoding the local geometric constraints that govern motion propagation along a kinematic chain (Fig.~\ref{fig:fig2}b). Although these relations are fundamental to physical action realisation, they have received limited attention in prior embodiment representations. Despite substantial structural differences, heterogeneous robots---including manipulators, dexterous hands, quadrupeds, humanoids, and mobile dual-arm systems---are represented within a unified typed-graph formalism (Fig.~\ref{fig:fig2}c).

Complementing the morphology corpus, the task suite examines whether the learned structural representations can mediate embodiment-conditioned action generation under scene-aligned settings. It spans two regimes with progressively broader embodiment variation. The first comprises fixed-base tabletop manipulation, where variation primarily arises from changes in robot arms, parallel-jaw grippers, three-finger grippers, and dexterous hands. The second comprises mobile and whole-body manipulation, where successful execution additionally requires base--arm, leg--arm, or whole-body coordination. By coupling large-scale structural data with diverse cross-embodiment tasks, EmbodiVerse-110K provides a unified setting for studying how a shared task intent can be translated into distinct physical realisations across heterogeneous robot bodies.

To achieve sufficient structural diversity, we construct the morphology corpus in three stages. We first collect and parse \(602\) real robot descriptions as structural prototypes. We then compose arms, hands, grippers, and mobile bases while preserving valid topology, motion-chain connectivity, and terminal semantics, yielding \(10{,}000\) composite morphologies. Finally, we perturb action-relevant attributes---including joint ranges, velocity and effort limits, local transforms, joint axes, link geometry, and end-effector parameters---to generate \(100{,}000\) physically constrained variants. As illustrated in Fig.~\ref{fig:fig2}d, these attributes directly determine feasible motion and interaction. The resulting \(110{,}602\) configurations preserve parseable kinematic chains, typed adjacent-axis relations, semantic endpoints, and graph-level statistics, enabling embodiment variation to be represented as structured physical knowledge rather than a coarse robot identifier\cite{sanchezgonzalez2018graphnetworks}.

\begin{figure*}[t!]
  \centering
  \includegraphics[width=\linewidth,height=0.82\textheight,keepaspectratio]{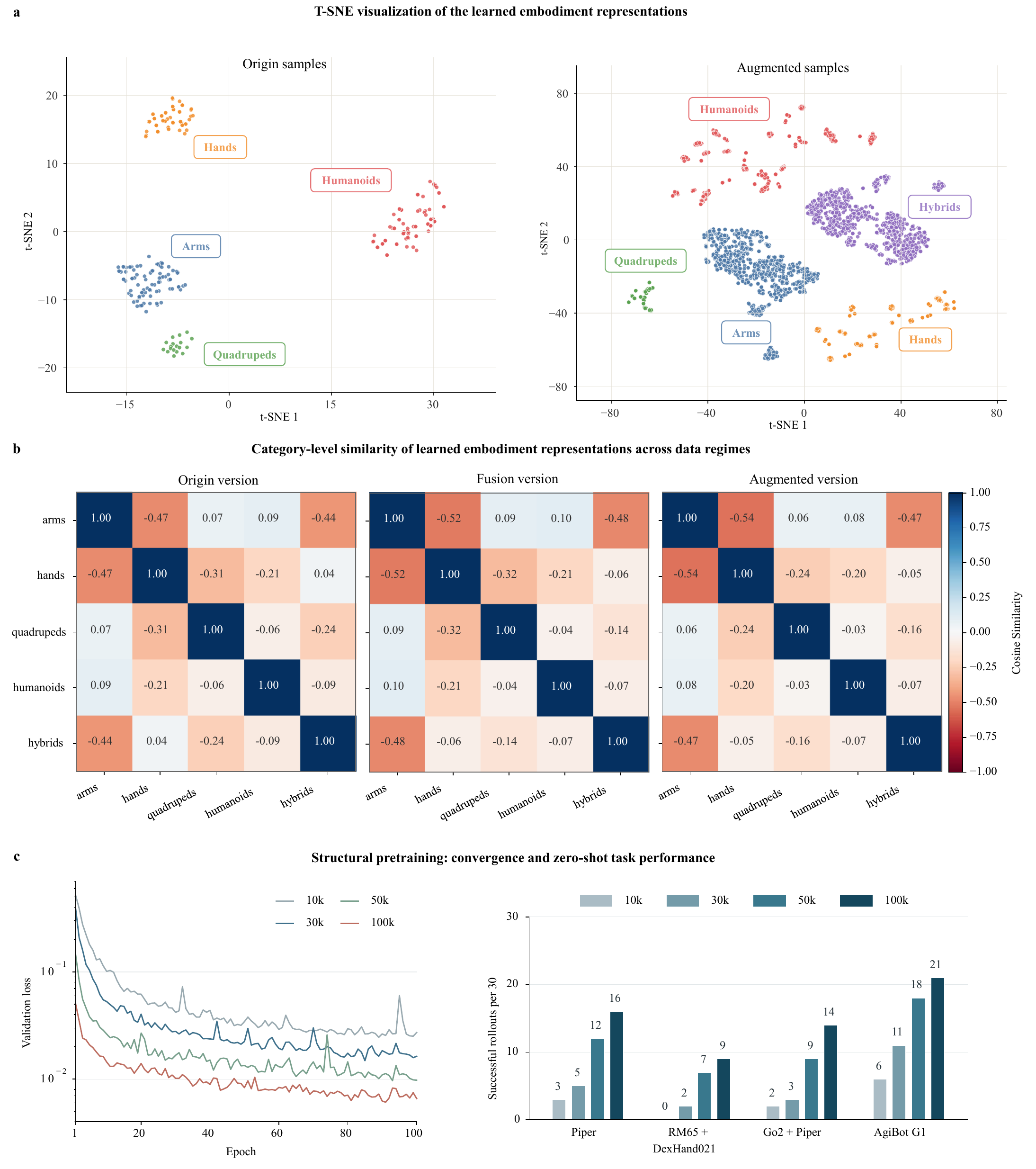}
  \vspace{0.45em}
    \caption{
      \textbf{Learned morphology embeddings reveal separable and interpretable embodiment structure.}
      \textbf{a,} t-SNE projections of StrucENC embeddings from original and augmented robot morphology graphs. Colours indicate embodiment categories.
      \textbf{b,} Cosine similarity between category-centroid embeddings under original, graph-fused and feature-augmented data regimes, quantifying structural proximity between embodiment classes in the learned representation space.
      \textbf{c,} Validation-loss trajectories during structure-encoder pretraining and successful zero-shot rollouts out of 30 trials for four held-out embodiments at the 10k, 30k, 50k and 100k evaluation scales.
      }
  \label{fig:fig3}
\end{figure*}

\subsection{Learning action-centric embodiment representations from EmbodiVerse-110K}

We evaluate whether the morphology encoder learns structurally discriminative representations from EmbodiVerse-110K. The t-SNE projections in Fig.~\ref{fig:fig3}a show that arms, hands, quadrupeds, humanoids, and hybrid robots occupy clearly separated regions in the learned embedding space. For the original robot descriptions, the major embodiment categories form compact clusters, indicating that the encoder captures category-level structural differences. After topology-preserving fusion and physically constrained augmentation, the representation space expands substantially and exhibits greater intra-category diversity, while the category boundaries remain coherent. In particular, the augmented samples preserve the separation between major morphology families and additionally organize hybrid embodiments into a distinct region, suggesting that the learned space is sensitive to both broad kinematic organization and finer structural variation.

The category-centroid similarities in Fig.~\ref{fig:fig3}b further show that the global geometry of the representation space remains stable across the original, fusion, and augmented data regimes. For example, the strong separation between arms and hands is preserved, with cosine similarity changing only from \(-0.47\) in the original set to \(-0.52\) and \(-0.54\) after fusion and augmentation, respectively. Other inter-category relationships likewise remain broadly consistent despite the substantial increase in morphology diversity. These results demonstrate that EmbodiVerse-110K enables the encoder to learn stable, separable, and interpretable embodiment representations that preserve meaningful structural relationships under large-scale morphology expansion.

\FloatBarrier

\subsection{Embodiment knowledge improves low-data and zero-shot action transfer}

\begin{figure*}[t]
  \centering
  \includegraphics[width=\linewidth,height=0.8\textheight,keepaspectratio]{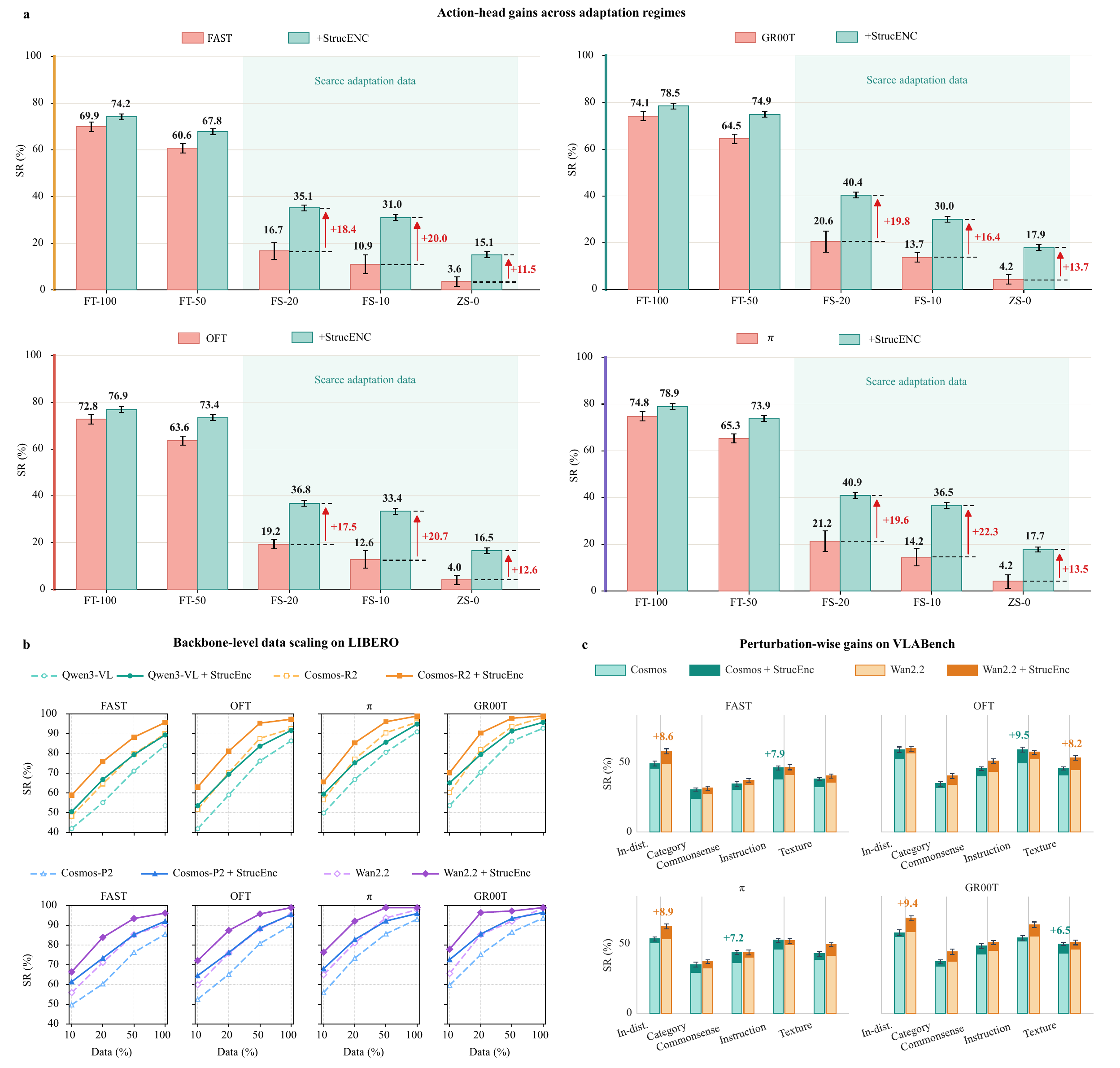}
  \vspace{0.45em}
  \caption{\textbf{Structural conditioning improves cross-embodiment transfer across adaptation regimes and benchmarks.}
  \textbf{a}, Cross-action-head gains under different amounts of adaptation data. The comparison covers fine-tuning, few-shot and zero-shot regimes (FT-100, FT-50, FS-20, FS-10, and ZS-0 represent the number of training demos used for the task, which are 100, 50, 20, 10, and 0 respectively.) across FAST, OFT, $\pi$ and GR00T action heads. StrucENC provides consistent gains over the baseline, with the largest improvements emerging when adaptation data is scarce.
  \textbf{b}, LIBERO data-scaling results across VLM and world-model backbones. Solid and dashed curves denote models with and without StrucENC, respectively, showing architecture-agnostic gains from morphology conditioning.
  \textbf{c}, VLABench success rates across perturbation dimensions. StrucENC improves robustness across in-distribution, category, commonsense, instruction and texture shifts.}
  \label{fig:fig4}
\end{figure*}

We next test whether explicit embodiment knowledge can bridge the gap between task-space reasoning and robot-specific action generation. When target-robot demonstrations are abundant, a policy can partially learn embodiment-specific behaviour directly from data. As adaptation data decrease, however, the policy must increasingly infer how a shared task intent can be realised through the morphology and capabilities of the target robot. We therefore compare policies with and without StrucENC across full fine-tuning, reduced-data fine-tuning, few-shot adaptation, and description-only zero-shot transfer.

We next assess how morphology-pretraining scale affects zero-shot transfer (Fig.~\ref{fig:fig3}c). The structure encoder exhibits stable validation-loss convergence, while downstream performance improves monotonically across the 10k, 30k, 50k and 100k evaluation settings for all four held-out embodiments. From 10k to 100k, successful rollouts increase from 3 to 16 out of 30 for Piper, 2 to 14 for Go2 + Piper, 0 to 9 for RM65 + DexHand021, and 6 to 21 for AgiBot G1. This consistent scale-dependent improvement suggests that broader morphology pretraining provides structural information that remains useful when transferring actions to unseen bodies.

Structural conditioning consistently improves all four action generators across the five adaptation regimes (Fig.~\ref{fig:fig4}a). The gains are modest under full-data fine-tuning, averaging approximately \(4.2\) percentage points across FAST, OFT, \(\pi\), and GR00T, but increase markedly as target-body data become scarce. In the 20-shot and 10-shot regimes, the average improvements reach approximately \(18.9\) and \(19.9\) percentage points, respectively. The largest individual gain is obtained with the \(\pi\) action head in the 10-shot setting, where success increases from \(14.2\%\) to \(36.5\%\). In the zero-shot regime, where only the target morphology description is provided, StrucENC raises success from \(3.6\)--\(4.2\%\) to \(15.1\)--\(17.9\%\) across the four action heads. These consistent improvements show that morphology representations provide actionable information even before any target-body demonstrations are observed.

The same effect generalises across foundation backbones and external evaluation protocols. On LIBERO, StrucENC improves data scaling for Qwen3-VL, Cosmos-Reason2, Cosmos-Predict2, and Wan2.2 across all four action heads (Fig.~\ref{fig:fig4}b). The separation between conditioned and unconditioned policies is most pronounced at \(10\%\) and \(20\%\) of the training data and narrows as supervision increases, further indicating that embodiment knowledge complements, rather than merely replaces, demonstration-based learning. On VLABench, structural conditioning also improves robustness across in-distribution evaluation and category, commonsense, instruction, and texture perturbations, with gains of up to \(9.5\) percentage points (Fig.~\ref{fig:fig4}c). Together, these results demonstrate that explicit morphology conditioning provides an architecture-agnostic mechanism for translating transferable task representations into body-feasible actions, with its greatest value emerging when target-specific supervision is limited or absent.

\clearpage

\subsection{Morphology descriptions govern cross-embodiment action feasibility}

\begin{figure*}[!ht]
  \centering
  \includegraphics[width=0.965\linewidth,height=0.88\textheight,keepaspectratio]{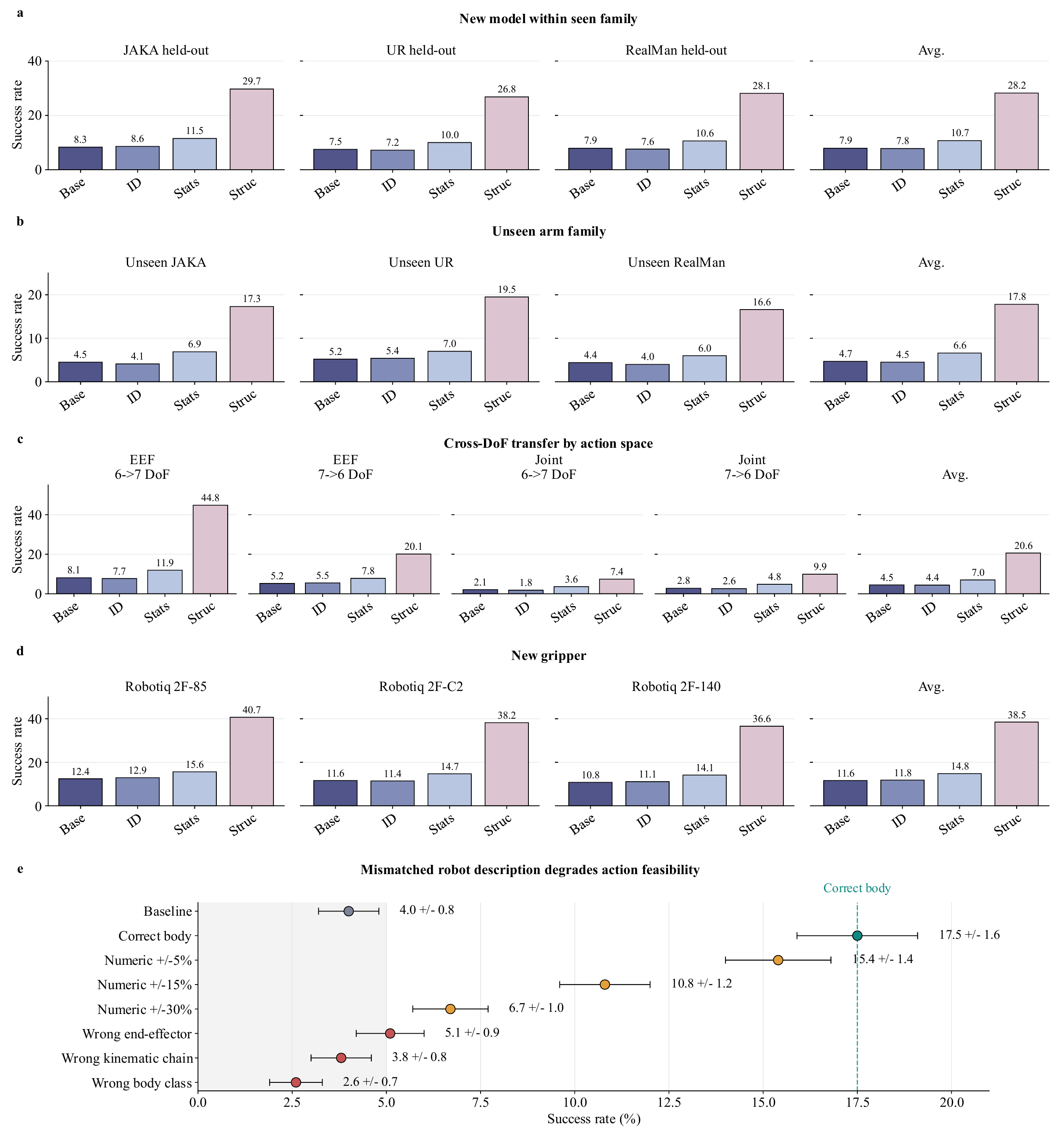}
  \vspace{0.45em}
  \caption{\textbf{Morphology-aware structure enables zero-shot transfer across robot families, action spaces and description-file perturbations.}
  \textbf{a}, New-model generalization within seen robot families. Models are trained on other members of the same JAKA, UR or RealMan family and evaluated on a held-out model; StrucENC gives the largest gains over the baseline, robot identity and morphology-statistics controls.
  \textbf{b}, Transfer to unseen arm families. When an entire manipulator family is held out during training, StrucENC remains substantially more effective than robot identity or hand-crafted structural statistics, indicating that learned morphology representations extrapolate beyond family labels.
  \textbf{c}, Cross-DoF transfer under different action spaces. Transfer between 6-DoF and 7-DoF arms is more effective in end-effector space than in joint space, but StrucENC consistently improves both settings, suggesting that morphology-aware routing helps bridge action-space mismatch.
 \textbf{ d}, New-gripper generalization. Holding out a Robotiq gripper variant tests end-effector morphology transfer while keeping the arm family visible; StrucENC yields the strongest improvement across all gripper variants.
 \textbf{e}, Description-file mismatch analysis. Success rates drop monotonically as the inference-time robot description is numerically perturbed or replaced by an incorrect end-effector, kinematic chain or body class, showing that the policy relies on the supplied morphology description rather than treating it as a passive identifier.}
  \label{fig:fig5}
\end{figure*}

We next evaluate whether EmbodiX can use morphology descriptions to adapt action generation across increasingly difficult embodiment shifts. Within seen robot families, StrucENC generalizes effectively to held-out robot models with different link geometries, joint limits, and reachable workspaces (Fig.~\ref{fig:fig5}a). Averaged across the JAKA, UR, and RealMan families, StrucENC increases the success rate from \(7.9\%\) to \(28.2\%\), substantially outperforming RobotID (\(7.8\%\)) and MorphStats (\(10.7\%\)). The advantage persists when an entire arm family is excluded from training (Fig.~\ref{fig:fig5}b): StrucENC raises average success from \(4.7\%\) to \(17.8\%\), whereas RobotID and MorphStats reach only \(4.5\%\) and \(6.6\%\), respectively. These results show that the learned structural representation extrapolates beyond memorized robot identities and coarse family-level statistics.

We further test transfer across degrees of freedom and action spaces (Fig.~\ref{fig:fig5}c). End-effector-space transfer is more robust than direct joint-space transfer, reflecting the reduced action-space mismatch under a shared Cartesian interface. Nevertheless, StrucENC consistently improves both settings. In \(6\)-to-\(7\)-DoF end-effector-space transfer, success increases from \(8.1\%\) to \(44.8\%\), while \(7\)-to-\(6\)-DoF transfer improves from \(5.2\%\) to \(20.1\%\). In joint space, StrucENC improves \(6\)-to-\(7\)-DoF transfer from \(2.1\%\) to \(7.4\%\) and \(7\)-to-\(6\)-DoF transfer from \(2.8\%\) to \(9.9\%\). Across all four settings, the average success rate rises from \(4.5\%\) to \(20.6\%\). StrucENC also generalizes across unseen end effectors (Fig.~\ref{fig:fig5}d), increasing average success from \(11.6\%\) to \(38.5\%\) across held-out Robotiq gripper variants. Together, these experiments demonstrate that fine-grained morphology knowledge supports transfer across robot models, arm families, action dimensionalities, and end-effector structures.

To determine whether these gains genuinely depend on the supplied robot description, we perturb or replace the morphology input at inference time (Fig.~\ref{fig:fig5}e). The correct description yields a success rate of \(17.5\%\), whereas numerical perturbations of \(\pm5\%\), \(\pm15\%\), and \(\pm30\%\) reduce performance monotonically to \(15.4\%\), \(10.8\%\), and \(6.7\%\), respectively. More severe structural mismatches cause larger failures: replacing the end effector, kinematic chain, or body class lowers success to \(5.1\%\), \(3.8\%\), and \(2.6\%\). The latter two results approach or fall below the unconditioned baseline of \(4.0\%\). This controlled degradation shows that EmbodiX does not treat the morphology description as a passive identifier; rather, it actively uses the supplied body structure to constrain action feasibility. Correct morphology descriptions are therefore essential for translating shared task intent into robot-native actions across unseen embodiments.

\clearpage
\FloatBarrier

\subsection{Unified intent actions transfer across task-level manipulation regimes}

We evaluate whether morphology descriptions provide actionable constraints when target-body supervision is scarce or absent. Figure~\ref{fig:fig6}a compares Baseline, RobotID, MorphStats, and StrucENC across ten manipulation tasks under 20-shot and zero-shot adaptation. In the 20-shot regime, StrucENC expands the task-level capability envelope consistently across both policy architectures. For Cosmos-Predict2 \(+\pi\), the mean success rate increases from \(22.5\%\) to \(39.1\%\), with gains of \(21.5\) percentage points on tool use and \(24.2\) points on long-horizon manipulation. For Wan2.2 \(+\) GR00T, the mean success rate rises from \(22.8\%\) to \(43.6\%\), including improvements of \(26.4\) points on door opening and \(27.6\) points on tool use. RobotID provides negligible benefit, whereas MorphStats yields only modest gains, indicating that robot identity and coarse global morphology statistics are insufficient to determine task-specific action feasibility.

The advantage becomes more pronounced when no target-body demonstrations are available. In zero-shot transfer, StrucENC improves the mean success rate from \(4.8\%\) to \(18.0\%\) for Cosmos-Predict2 \(+\pi\), and from \(5.5\%\) to \(21.6\%\) for Wan2.2 \(+\) GR00T. The improvements remain consistent across all ten tasks, reaching \(18.1\) and \(20.6\) points on peg insertion and \(18.9\) and \(21.7\) points on tool use, respectively. These results show that the morphology description is not merely an auxiliary identifier: its learned structural representation supplies the physical constraints required to translate a shared task intent into feasible robot-native actions, particularly when embodiment-specific experience is limited or unavailable.

\subsection{EmbodiX generalizes across task, scene and hardware shifts}

\begin{figure*}[!ht]
  \centering  \includegraphics[width=\linewidth,height=0.92\textheight,keepaspectratio]{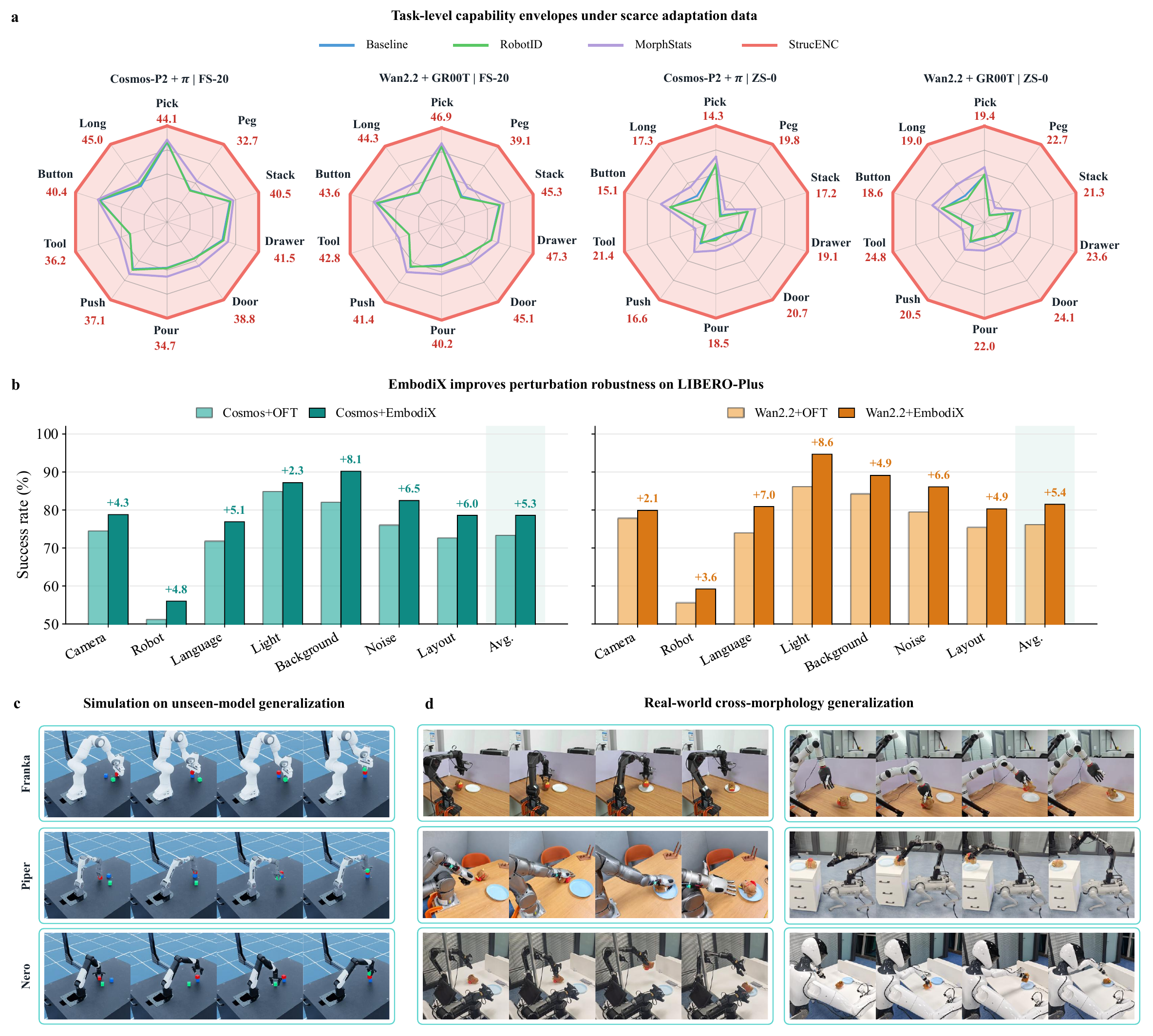}
  \vspace{0.45em}
  \caption{\textbf{EmbodiX improves low-data, perturbed and cross-morphology robot transfer.}
  \textbf{a}, Task-level capability envelopes under scarce adaptation data. Radar plots show the task-wise success profile across ten tabletop manipulation tasks, and dumbbell plots show the corresponding task-level gains from baseline to StrucENC-enabled policies under few-shot and zero-shot regimes.
  \textbf{b}, LIBERO-Plus perturbation robustness. Success rates are reported across camera, robot, language, lighting, background, noise and layout perturbations using Cosmos+OFT and Wan2.2+OFT backbones. EmbodiX consistently improves both backbone families, indicating that morphology-aware conditioning complements visual and task robustness.
  \textbf{c}, Simulation rollouts on unseen-model generalization. Representative trajectories show transfer across unseen manipulator embodiments in the same tabletop task family.
  \textbf{d}, Real-world cross-morphology demonstrations. EmbodiX transfers action generation across different robot bodies and end-effectors, including single-arm and dexterous-hand settings.}
  \label{fig:fig6}
\end{figure*}

The task-level results in Fig.~\ref{fig:fig6}a establish that EmbodiX generalizes across manipulation regimes with distinct requirements for reachability, contact formation, tool interaction, and temporal coordination. We next evaluate whether this advantage persists under visual shifts. On LIBERO-Plus, EmbodiX consistently improves robustness across camera, robot appearance, language, illumination, background, noise, and layout perturbations (Fig.~\ref{fig:fig6}b). With Cosmos, the average success rate increases by \(5.3\) percentage points, with the largest gain of \(8.1\) points under background variation. With Wan2.2, EmbodiX yields an average gain of \(5.4\) points, including improvements of \(8.6\) and \(7.0\) points under illumination and language perturbations, respectively. These gains show that morphology conditioning remains effective when observations and instructions deviate from the training distribution.

EmbodiX also transfers across hardware configurations. In simulation, the same policy generalizes to unseen Franka, Piper, and Nero models with distinct kinematic structures and workspaces (Fig.~\ref{fig:fig6}c). More importantly, the real-world rollouts in Fig.~\ref{fig:fig6}d demonstrate cross-morphology transfer across multiple manipulation tasks. The policy adapts its approach trajectory, contact strategy, and execution to the target hardware without requiring a separately trained robot-specific controller. Together, these results demonstrate that EmbodiX generalizes across task, scene, and hardware shifts, enabling shared task intent to be realised as morphology-compatible actions in both simulation and the physical world.

\FloatBarrier

\clearpage
\section{Methods}

Current robot foundation models can transfer task understanding across scenes and instructions, but their action-generation modules remain tightly coupled to the robot morphology, degrees of freedom, end effector and control interface used during training. This coupling limits deployment on unseen heterogeneous embodiments: the model may recognize the task, but it does not necessarily know how the task should be physically realized by a new body. We formulate cross-embodiment robot control as conditional action generation through three spaces: Task Space, Morphology Space and Native Action Space. Given the visual observation history \(o^{\mathrm{vis}}_{\le t}\), language instruction \(\ell\), proprioceptive robot state \(\st\) and morphology graph \(\Gr\) of the target robot \(r\), EmbodiX predicts a native robot command \(\ut\):
\begin{equation}
    \ut = \Pi(o^{\mathrm{vis}}_{\le t},\ell,\st,\Gr).
\end{equation}
The graph \(\Gr\) is parsed from standard robot description files, including URDF, USD or MJCF. EmbodiX first aligns task signals and embodiment structure in Morphology Space, predicts an embodiment-agnostic intent action \(\apred\), and then retargets it to the native control interface of the target robot through capability boundary modelling and an analytic realization function \(\Gamma_r\).

\subsection{Action-Centric Embodiment Representation}

For each robot \(r\), its description file is parsed into a typed morphology graph:
\begin{equation}
    \Gr=(\Vr,\Er,X_r,A_r,g_r),
\end{equation}
where \(\Vr\) and \(\Er\) denote the node and edge sets, and \(X_r\), \(A_r\) and \(g_r\) denote node features, edge features and graph-level features, respectively. Each joint node is represented by a 34-dimensional vector, consisting of 25 raw kinematic attributes and 9 derived structural-role attributes. Each edge is represented by an 18-dimensional vector describing adjacent screw-axis relations and relative transforms. The 7-dimensional graph-level descriptor summarizes robot scale, graph size, movable and fixed joint composition, endpoint count and branch count.

These graph variables are organized into four action-relevant embodiment factors. Reachability is determined by joint axes, joint limits, link geometry and scale, and specifies whether a target can be reached. Kinematic-chain structure is determined by root-to-endpoint paths, branches and adjacent-axis relations, and specifies which chain should realize an action. Contact formation is determined by the end effector, fingertips and hand topology, and specifies grasping and contact modes. Body support and mobility are determined by bases, wheels, feet, legs and torso chains, and specify mobile support and whole-body coordination.

The structural encoder \(E_\phi\) follows a GraphGPS-style architecture with edge-aware local message passing and global attention. Given \(\Gr\), the encoder produces node-level, chain-level and graph-level morphology representations:
\begin{align}
    \Hr &= \{h_{r,1},\ldots,h_{r,N}\}
        = E_{\mathrm{node}}(\Gr), \\
    z_{r,j}^{c} &=
        \rho_c\!\left(\{h_{r,i}\mid i\in P_j\},\Gr\right),
        \qquad j=1,\ldots,K,\\
    \Zc &= \{z_{r,1}^{c},\ldots,z_{r,K}^{c}\},\\
    \zg &= \rho_g\!\left(\{h_{r,i}\}_{i=1}^{N},g_r\right).
\end{align}
Here, \(\Hr\) denotes node tokens that retain joint-level constraints, screw-axis geometry and local topology. \(P_j\) denotes the \(j\)-th root-to-endpoint path. \(\Zc\) denotes chain tokens that explicitly represent the available motion chains. \(\zg\) denotes a global morphology descriptor summarizing robot category, scale, module composition and coarse control capability. Together, these three outputs instantiate Morphology Space: node tokens support local constraint diagnosis, chain tokens support task-to-chain routing, and the global descriptor supports morphology-level modulation.

\subsection{Unified embodiment-agnostic intent action space}

EmbodiX separates task understanding from embodiment-specific action realization. A VLA or WAM backbone encodes visual observation history and language instruction into a task representation:
\begin{equation}
    \Ht=f_{\theta}(o^{\mathrm{vis}}_{\le t},\ell).
\end{equation}
The proprioceptive state \(\st\) is not injected into the semantic backbone. Instead, it is provided to the downstream action head, where it constrains the current physically executable action.

To avoid directly aligning native control interfaces across robots, EmbodiX defines a unified embodiment-agnostic intent action in Morphology Space:
\begin{equation}
    \aint=
    [a_t^{\mathrm{nav}},
    a_{t,1}^{\mathrm{ee}},
    a_{t,1}^{\mathrm{grasp}},
    a_{t,2}^{\mathrm{ee}},
    a_{t,2}^{\mathrm{grasp}}],
\end{equation}
where
\begin{align}
    a_t^{\mathrm{nav}} &=
    [v_x,v_y,\omega_z,\mathrm{stop}]\in\mathbb{R}^{4},\\
    a_{t,m}^{\mathrm{ee}} &\in\mathbb{R}^{6},\\
    a_{t,m}^{\mathrm{grasp}} &\in\mathbb{R}^{7}.
\end{align}
The navigation subspace \(a_t^{\mathrm{nav}}\) specifies base motion. The end-effector subspace \(a_{t,m}^{\mathrm{ee}}\) specifies a 6-DoF end-effector motion parameter for the \(m\)-th manipulation subspace. The grasp subspace \(a_{t,m}^{\mathrm{grasp}}\) specifies the corresponding grasping or contact parameter. Thus, an instruction such as picking up a cup is represented as an embodiment-agnostic intermediate action rather than as a platform-specific joint vector, action token or control-frequency-dependent command.

\subsection{Task-to-chain morphology routing}

The same task can require different motion chains on different robots. Task-to-chain morphology routing uses the task representation and the global morphology descriptor to query candidate chain tokens, thereby assigning each action subspace to a compatible execution chain of the target embodiment. For the \(m\)-th action subspace, let \(e_m\) be a learnable action-subspace embedding. The corresponding \(\mathbf{Q}\), \(\mathbf{K}\) and \(\mathbf{V}\) are
\begin{align}
    \mathbf{Q}_{t,m}
    &= W_Q[\Ht;e_m;\zg],\\
    \mathbf{K}_r^{c}
    &= W_K\Zc,\\
    \mathbf{V}_r^{c}
    &= W_V\Zc.
\end{align}
The routing weights and chain-conditioned context are
\begin{equation}
    \alpha_{t,m}
    =
    \mathrm{softmax}
    \left(
    \frac{\mathbf{Q}_{t,m}(\mathbf{K}_r^{c})^\top}{\sqrt{d}}
    \right),
\end{equation}
\begin{equation}
    \bar z_{t,m}^{c}
    =
    \alpha_{t,m}\mathbf{V}_r^{c}.
\end{equation}
The weight \(\alpha_{t,m}\) specifies how the task intent for the \(m\)-th action subspace is distributed over candidate motion chains, and \(\bar z_{t,m}^{c}\) is the resulting chain-conditioned context. This mechanism allows the same intent to select different realization chains on single-arm robots, dual-arm robots, mobile manipulators, quadruped manipulators and humanoid platforms.

The routed chain context is then provided to the morphology-conditioned action head:
\begin{align}
    \hat a_t^{\mathrm{nav}}
    &= \pi_{\mathrm{nav}}(\Ht,\st,\zg),\\
    \hat a_{t,m}^{\mathrm{ee}}
    &= \pi_{\mathrm{ee}}(\Ht,\st,\bar z_{t,m}^{c},\zg),\\
    \hat a_{t,m}^{\mathrm{grasp}}
    &= \pi_{\mathrm{grasp}}(\Ht,\st,\bar z_{t,m}^{c},\zg).
\end{align}
The navigation subspace is modulated by global morphology and the current state, whereas end-effector motion and grasp subspaces are jointly conditioned on the task representation, proprioception, chain-conditioned context and global morphology descriptor.

\subsection{Embodiment-grounded capability boundary modelling}

A unified intent action alone does not guarantee executability because the target robot may not contain a mobile base, a second manipulation arm, dexterous hand degrees of freedom or the required contact mode. EmbodiX therefore deterministically parses a capability mask from the morphology graph:
\begin{equation}
    \Mr=m(\Gr),\qquad \Mr\in\{0,1\}^{D},
\end{equation}
where \(D\) is the dimensionality of the unified intent action. The mask encodes which action subspaces and degrees of freedom are supported by the target embodiment and closes unsupported or infeasible capabilities after action prediction:
\begin{equation}
    \atilde=\Mr\odot\apred.
\end{equation}
Capability boundary modelling allows the policy to share task knowledge in a unified intent space while preventing predictions for structures that do not exist on the target body. For example, the navigation subspace is masked for a fixed-base arm, the second manipulation subspace is masked for a single-arm robot, and dexterous-hand contact parameters are reduced to the low-dimensional grasp parameters supported by a parallel gripper.

\subsection{Intent-to-native action retargeting}

The analytic realization function \(\Gamma_r\) converts the masked intent action into a native command for the target robot:
\begin{equation}
    \ut=\Gamma_r(\atilde,\Gr,\st).
\end{equation}
This step does not learn a new low-level controller. Instead, it uses the parseable structural constraints in \(\Gr\) to perform intent-to-native action retargeting. For end-effector motion, \(\Gamma_r\) applies forward kinematics, inverse kinematics, differential inverse kinematics and joint-limit projection to produce joint-level commands. For mobile manipulation, \(\Gamma_r\) combines navigation and manipulation subspaces through base-arm coordination. For different end effectors, \(\Gamma_r\) retargets grasp or contact parameters to gripper primitives, hand-synergy commands or the command format accepted by the platform controller. This analytic layer grounds the embodiment-agnostic intent action in the native control interface of each robot.

\subsection{Training objectives}

EmbodiX is trained in two stages. In the first stage, the structural encoder \(E_\phi\) is pretrained on EmbodiVerse-110K to learn multi-granular representations of embodiment structure, kinematic chains, contact structures and mobile support. In the second stage, the structural encoder is frozen, and we train the morphology-conditioned action head, task-to-chain routing and capability-aware action prediction. Unless otherwise specified, all \(\lambda\) and \(\beta\) terms are preset loss-weight hyperparameters.

\paragraph{Stage 1: embodiment structural pretraining.}
Given the robot morphology graph dataset \(\Dbody=\{\Gr\}\), the structural encoder outputs
\begin{equation}
    \Hr,\Zc,\zg = E_{\phi}(\Gr).
\end{equation}
This pretraining stage constrains only embodiment structure representations and does not train the second-stage action routing or policy. Let \(\Omega_V\) and \(\Omega_E\) denote masked node and edge sets, respectively. The structural pretraining objective is
\begin{equation}
    L_{\mathrm{struc}}
    =
    \lambda_{\mathrm{reach}}L_{\mathrm{reach}}
    +\lambda_{\mathrm{chain}}L_{\mathrm{chain}}
    +\lambda_{\mathrm{contact}}L_{\mathrm{contact}}
    +\lambda_{\mathrm{mobile}}L_{\mathrm{mobile}} .
\end{equation}
The four terms are
\begin{equation}
    L_{\mathrm{reach}}
    =
    \frac{1}{|\Omega_V|}
    \sum_{i\in\Omega_V}
    \left[
    \|\hat{x}_i-x_i\|_1
    +\beta_{n}^{t}\mathrm{CE}(\hat{p}_i,p_i)
    \right],
\end{equation}
\begin{equation}
    L_{\mathrm{chain}}
    =
    \frac{1}{|\Omega_E|}
    \sum_{(i,j)\in\Omega_E}
    \left[
    \|\hat{a}_{ij}-a_{ij}\|_1
    +\beta_{e}^{r}\mathrm{CE}(\hat{r}_{ij},r_{ij})
    \right],
\end{equation}
\begin{equation}
    L_{\mathrm{contact}}
    =
    -\frac{1}{N}\sum_{i=1}^{N}
    \left[
    b_i\log\sigma(\hat{b}_i)
    +(1-b_i)\log(1-\sigma(\hat{b}_i))
    \right],
\end{equation}
\begin{equation}
    L_{\mathrm{mobile}}
    =
    \mathrm{CE}(\hat{c},c_r).
\end{equation}
Here, \(p_i\), \(r_{ij}\), \(b_i\) and \(c_r\) denote node type, adjacent-axis relation, endpoint-parent label and morphology category, respectively. The four losses correspond to reachability, kinematic-chain routing, contact formation and mobile support. Reachability and kinematic-chain structure are weighted as the primary supervision signals for heterogeneous manipulation transfer.

\paragraph{Stage 2: morphology-conditioned action training.}
The second stage uses scene-aligned multi-embodiment action data:
\begin{equation}
    \Dact
    =
    \{(o^{\mathrm{vis}}_{\le t},\ell,\st,\Gr,\astar)\}.
\end{equation}
The target \(\astar\) is the supervised intent action obtained by parameterizing demonstrations in the unified intent action space. The predicted action \(\apred\) is the model output in the same space, whereas \(\ut\) is the native command after retargeting by \(\Gamma_r\). The pretrained structural encoder is frozen:
\begin{equation}
    \Hr,\Zc,\zg = E_{\phi^\star}(\Gr),
    \qquad
    \nabla_{\phi^\star}L_{\mathrm{stage2}} = 0.
\end{equation}
The action head predicts
\begin{equation}
    \apred = \pi_{\psi}(\Ht,\st,\Zc,\zg).
\end{equation}
The complete training objective is
\begin{equation}
    L_{\mathrm{stage2}}
    =
    L_{\mathrm{act}}
    +\lambda_{\mathrm{route}}L_{\mathrm{route}}
    +\lambda_{\mathrm{phys}}L_{\mathrm{phys}}.
\end{equation}
The action imitation term is
\begin{equation}
    L_{\mathrm{act}}
    =
    \mathbb{E}_{\Dact}
    \left[
    \left\|
    \Mr\odot
    \left(
    \pi_{\psi}(f_{\theta}(o^{\mathrm{vis}}_{\le t},\ell),\st,\Zc,\zg)
    -\astar
    \right)
    \right\|_1
    \right],
    \qquad
    \Mr=m(\Gr).
\end{equation}
The routing and physical feasibility terms are
\begin{equation}
    L_{\mathrm{route}}
    =
    \frac{1}{K_a}
    \sum_{m=1}^{K_a}
    \mathrm{CE}(\alpha_{t,m},y_{t,m}^{c}),
\end{equation}
\begin{equation}
    L_{\mathrm{phys}}
    =
    \mathbb{E}_{\Dact}
    \left[
    P_r(\apred,\Gr,\st)
    \right].
\end{equation}
The chain-routing label \(y_{t,m}^{c}\) is determined from the control interface, target endpoint and analytic realization chain used in the demonstration. \(L_{\mathrm{act}}\) supervises intent action prediction within the capability boundary, \(L_{\mathrm{route}}\) constrains task-to-chain assignment, and \(L_{\mathrm{phys}}\) suppresses actions outside the physical boundary of the target embodiment.

\section{Discussion}

EmbodiX uses a standard robot description to adapt a learned policy to a different body. In our transfer experiments, the policy controlled a new arm or gripper without target-body demonstrations or parameter updates. The Supplementary Video illustrates how different robots execute these tasks.

EmbodiVerse-110K provides 110,602 configurations for learning how joint structure constrains motion and contact. These include real robot descriptions, topology-preserving compositions and physically constrained variants. Separating morphology pretraining from task training lets the encoder learn from bodies for which no task demonstrations are available. Task training then uses demonstrations from source robots.

Earlier approaches align action representations, standardise data collection or reduce visual differences between robots \cite{zha2026lap,liu2026rdt2,piseno2026cloak}. Others separate interaction from kinematics or encode morphology within a particular controller \cite{wang2026kite,butterfield2024mihgnn,luo2025gcnt,morphologytransformer2026,hao2024heteromorpheus,xmorph2026}. In EmbodiX, the same body representation can condition different policy backbones and action heads. The target robot's description and current state supply the information needed to adapt the action.

EmbodiX improved success in 77 of 80 matched comparisons across 16 backbone and action-head combinations. The gains were largest when target-body demonstrations were scarce or absent. Success rose from 8.1\% to 44.8\% in transfer to a seven-degree-of-freedom arm and from 11.6\% to 38.5\% across 36 unseen arm--gripper combinations. Supplying an incorrect body description reduced performance, linking the gains to the physical structure specified at inference.

\newpage
\noindent
The strongest evidence for transfer comes from changes in arm kinematics, end effectors and component combinations. The manipulation benchmarks and physical robot experiments also show that morphology can complement visual and task information. An open question is whether the same approach can handle changes in sensing, compliance or dynamics. These properties matter when two robots with similar joint layouts respond differently to the same command. Testing such cases would clarify when a robot description is sufficient to reuse a policy and when further experience is needed.

\enlargethispage{-160pt}
\vspace{50pt}
\bibliography{references}

@inproceedings{brohan2023rt1,
  author    = {Brohan, Anthony and Brown, Noah and Carbajal, Justice and
               Chebotar, Yevgen and Dabis, Joseph and Finn, Chelsea and
               Gopalakrishnan, Keerthana and Hausman, Karol and Herzog, Alexander and
               Hsu, Jasmine and Ibarz, Julian and Ichter, Brian and Irpan, Alex and
               Jackson, Tomas and Jesmonth, Sally and Joshi, Nikhil and
               Julian, Ryan and Kalashnikov, Dmitry and Kuang, Yuheng and
               Leal, Isabel and Lee, Kuang-Huei and Levine, Sergey and Lu, Yao and
               Malla, Utsav and Manjunath, Deeksha and Mordatch, Igor and
               Nachum, Ofir and Parada, Carolina and Peralta, Jodilyn and
               Perez, Emily and Pertsch, Karl and Quiambao, Jornell and Rao, Kanishka and
               Ryoo, Michael S. and Salazar, Grecia and Sanketi, Pannag R. and
               Sayed, Kevin and Singh, Jaspiar and Sontakke, Sumedh and Stone, Austin and
               Tan, Clayton and Tran, Huong and Vanhoucke, Vincent and Vega, Steve and
               Vuong, Quan H. and Xia, Fei and Xiao, Ted and Xu, Peng and
               Xu, Sichun and Yu, Tianhe and Zitkovich, Brianna},
  title     = {{RT-1}: Robotics Transformer for Real-World Control at Scale},
  booktitle = {Proceedings of Robotics: Science and Systems},
  year      = {2023},
  address   = {Daegu, Republic of Korea},
  month     = jul,
  doi       = {10.15607/RSS.2023.XIX.025},
  url       = {https://doi.org/10.15607/RSS.2023.XIX.025}
}

@inproceedings{zhao2023aloha,
  author    = {Zhao, Tony Z. and Kumar, Vikash and Levine, Sergey and Finn, Chelsea},
  title     = {Learning Fine-Grained Bimanual Manipulation with Low-Cost Hardware},
  booktitle = {Proceedings of Robotics: Science and Systems},
  year      = {2023},
  address   = {Daegu, Republic of Korea},
  month     = jul,
  doi       = {10.15607/RSS.2023.XIX.016},
  url       = {https://doi.org/10.15607/RSS.2023.XIX.016}
}

@article{chi2025diffusion,
  author  = {Chi, Cheng and Xu, Zhenjia and Feng, Siyuan and
             Cousineau, Eric and Du, Yilun and Burchfiel, Benjamin and
             Tedrake, Russ and Song, Shuran},
  title   = {Diffusion Policy: Visuomotor Policy Learning via Action Diffusion},
  journal = {The International Journal of Robotics Research},
  year    = {2025},
  volume  = {44},
  number  = {10--11},
  pages   = {1684--1704},
  doi     = {10.1177/02783649241273668},
  url     = {https://doi.org/10.1177/02783649241273668}
}

@inproceedings{jang2022bcz,
  author    = {Jang, Eric and Irpan, Alex and Khansari, Mohi and
               Kappler, Daniel and Ebert, Frederik and Lynch, Corey and
               Levine, Sergey and Finn, Chelsea},
  title     = {{BC-Z}: Zero-Shot Task Generalization with Robotic Imitation Learning},
  booktitle = {Proceedings of the 5th Conference on Robot Learning},
  series    = {Proceedings of Machine Learning Research},
  volume    = {164},
  pages     = {991--1002},
  year      = {2022},
  publisher = {PMLR},
  url       = {https://proceedings.mlr.press/v164/jang22a.html}
}

@inproceedings{dasari2020robonet,
  author    = {Dasari, Sudeep and Ebert, Frederik and Tian, Stephen and
               Nair, Suraj and Bucher, Bernadette and Schmeckpeper, Karl and
               Singh, Siddharth and Levine, Sergey and Finn, Chelsea},
  title     = {{RoboNet}: Large-Scale Multi-Robot Learning},
  booktitle = {Proceedings of the Conference on Robot Learning},
  series    = {Proceedings of Machine Learning Research},
  volume    = {100},
  pages     = {885--897},
  year      = {2020},
  publisher = {PMLR},
  url       = {https://proceedings.mlr.press/v100/dasari20a.html}
}

@inproceedings{walke2023bridgedatav2,
  author    = {Walke, Homer Rich and Black, Kevin and Zhao, Tony Z. and
               Vuong, Quan and Zheng, Chongyi and Hansen-Estruch, Philippe and
               He, Andre Wang and Myers, Vivek and Kim, Moo Jin and Du, Max and
               Lee, Abraham and Fang, Kuan and Finn, Chelsea and Levine, Sergey},
  title     = {{BridgeData V2}: A Dataset for Robot Learning at Scale},
  booktitle = {Proceedings of the 7th Conference on Robot Learning},
  series    = {Proceedings of Machine Learning Research},
  volume    = {229},
  pages     = {1723--1736},
  year      = {2023},
  publisher = {PMLR},
  url       = {https://proceedings.mlr.press/v229/walke23a.html}
}

@inproceedings{mandlekar2022robomimic,
  author    = {Mandlekar, Ajay and Xu, Danfei and Wong, Josiah and
               Nasiriany, Soroush and Wang, Chen and Kulkarni, Rohun and
               Fei-Fei, Li and Savarese, Silvio and Zhu, Yuke and
               Mart{\'i}n-Mart{\'i}n, Roberto},
  title     = {What Matters in Learning from Offline Human Demonstrations for Robot Manipulation},
  booktitle = {Proceedings of the 5th Conference on Robot Learning},
  series    = {Proceedings of Machine Learning Research},
  volume    = {164},
  pages     = {1678--1690},
  year      = {2022},
  publisher = {PMLR},
  url       = {https://proceedings.mlr.press/v164/mandlekar22a.html}
}

@inproceedings{wang2018nervenet,
  author    = {Wang, Tingwu and Liao, Renjie and Ba, Jimmy and Fidler, Sanja},
  title     = {{NerveNet}: Learning Structured Policy with Graph Neural Networks},
  booktitle = {International Conference on Learning Representations},
  year      = {2018},
  url       = {https://openreview.net/forum?id=S1sqHMZCb}
}

@inproceedings{huang2020sharedmodular,
  author    = {Huang, Wenlong and Mordatch, Igor and Pathak, Deepak},
  title     = {One Policy to Control Them All: Shared Modular Policies for Agent-Agnostic Control},
  booktitle = {Proceedings of the 37th International Conference on Machine Learning},
  series    = {Proceedings of Machine Learning Research},
  volume    = {119},
  pages     = {4455--4464},
  year      = {2020},
  publisher = {PMLR},
  url       = {https://proceedings.mlr.press/v119/huang20d.html}
}

@inproceedings{xiong2023modumorph,
  author    = {Xiong, Zheng and Beck, Jacob and Whiteson, Shimon},
  title     = {Universal Morphology Control via Contextual Modulation},
  booktitle = {Proceedings of the 40th International Conference on Machine Learning},
  series    = {Proceedings of Machine Learning Research},
  volume    = {202},
  pages     = {38286--38300},
  year      = {2023},
  publisher = {PMLR},
  url       = {https://proceedings.mlr.press/v202/xiong23a.html}
}

@inproceedings{xiong2024hyperdistill,
  author    = {Xiong, Zheng and Vuorio, Risto and Beck, Jacob and
               Zimmer, Matthieu and Shao, Kun and Whiteson, Shimon},
  title     = {Distilling Morphology-Conditioned Hypernetworks for Efficient Universal Morphology Control},
  booktitle = {Proceedings of the 41st International Conference on Machine Learning},
  series    = {Proceedings of Machine Learning Research},
  volume    = {235},
  pages     = {54777--54791},
  year      = {2024},
  publisher = {PMLR},
  url       = {https://proceedings.mlr.press/v235/xiong24c.html}
}

@inproceedings{sanchezgonzalez2018graphnetworks,
  author    = {Sanchez-Gonzalez, Alvaro and Heess, Nicolas and
               Springenberg, Jost Tobias and Merel, Josh and
               Riedmiller, Martin and Hadsell, Raia and Battaglia, Peter},
  title     = {Graph Networks as Learnable Physics Engines for Inference and Control},
  booktitle = {Proceedings of the 35th International Conference on Machine Learning},
  series    = {Proceedings of Machine Learning Research},
  volume    = {80},
  pages     = {4470--4479},
  year      = {2018},
  publisher = {PMLR},
  url       = {https://proceedings.mlr.press/v80/sanchez-gonzalez18a.html}
}

@article{gupta2021embodied,
  author  = {Gupta, Agrim and Savarese, Silvio and Ganguli, Surya and Fei-Fei, Li},
  title   = {Embodied Intelligence via Learning and Evolution},
  journal = {Nature Communications},
  year    = {2021},
  volume  = {12},
  pages   = {5721},
  doi     = {10.1038/s41467-021-25874-z},
  url     = {https://doi.org/10.1038/s41467-021-25874-z}
}

@misc{wanteam2025wan22,
  author       = {{Wan Team}},
  title        = {{Wan2.2}: Open and Advanced Large-Scale Video Generative Models},
  year         = {2025},
  howpublished = {\url{https://github.com/Wan-Video/Wan2.2}},
  note         = {Model weights and inference code, accessed 11 July 2026}
}

@article{bai2025qwen3vl,
  title         = {{Qwen3-VL Technical Report}},
  author        = {Bai, Shuai and Cai, Yuxuan and Chen, Ruizhe and Chen, Keqin and Chen, Xionghui and Cheng, Zesen and others},
  journal       = {arXiv preprint arXiv:2511.21631},
  year          = {2025},
  eprint        = {2511.21631},
  archivePrefix = {arXiv},
  primaryClass  = {cs.CV},
  url           = {https://arxiv.org/abs/2511.21631}
}

@misc{nvidia2025cosmosreason2,
  author       = {{NVIDIA}},
  title        = {{Cosmos-Reason2}},
  year         = {2025},
  howpublished = {NVIDIA official model and code release},
  url          = {https://github.com/nvidia-cosmos/cosmos-reason2},
  note         = {Accessed 13 July 2026}
}

@misc{nvidia2025cosmospredict2,
  author       = {{NVIDIA}},
  title        = {{Cosmos-Predict2}},
  year         = {2025},
  howpublished = {NVIDIA official model and code release},
  url          = {https://github.com/nvidia-cosmos/cosmos-predict2},
  note         = {Accessed 13 July 2026}
}

@inproceedings{kim2025oft,
  author    = {Kim, Moo Jin and Finn, Chelsea and Liang, Percy},
  title     = {Fine-Tuning Vision-Language-Action Models: Optimizing Speed and Success},
  booktitle = {Proceedings of Robotics: Science and Systems},
  year      = {2025},
  address   = {Los Angeles, CA, USA},
  month     = jun,
  doi       = {10.15607/RSS.2025.XXI.017},
  url       = {https://doi.org/10.15607/RSS.2025.XXI.017}
}

@article{community2026starvla,
  title         = {StarVLA: A Lego-like Codebase for Vision-Language-Action Model Developing},
  author        = {{StarVLA Community}},
  journal       = {arXiv preprint arXiv:2604.05014},
  year          = {2026},
  eprint        = {2604.05014},
  archivePrefix = {arXiv},
  primaryClass  = {cs.RO}
}

@inproceedings{driess2023palme,
  author    = {Driess, Danny and Xia, Fei and Sajjadi, Mehdi S. M. and Lynch, Corey and Chowdhery, Aakanksha and Ichter, Brian and Wahid, Ayzaan and Tompson, Jonathan and Vuong, Quan and Yu, Tianhe and Huang, Wenlong and Chebotar, Yevgen and Sermanet, Pierre and Duckworth, Daniel and Levine, Sergey and Vanhoucke, Vincent and Hausman, Karol and Toussaint, Marc and Greff, Klaus and Zeng, Andy and Mordatch, Igor and Florence, Pete},
  title     = {{PaLM-E}: An Embodied Multimodal Language Model},
  booktitle = {Proceedings of the 40th International Conference on Machine Learning},
  series    = {Proceedings of Machine Learning Research},
  volume    = {202},
  pages     = {8469--8488},
  year      = {2023},
  publisher = {PMLR},
  url       = {https://proceedings.mlr.press/v202/driess23a.html}
}

@inproceedings{zitkovich2023rt,
  author    = {Zitkovich, Brianna and Yu, Tianhe and Xu, Sichun and Xu, Peng and Xiao, Ted and Xia, Fei and Wu, Jialin and Wohlhart, Paul and Welker, Stefan and Wahid, Ayzaan and Vuong, Quan and Vanhoucke, Vincent and Tran, Huong and Soricut, Radu and Singh, Anikait and Singh, Jaspiar and Sermanet, Pierre and Sanketi, Pannag R. and Salazar, Grecia and Ryoo, Michael S. and Reymann, Krista and Rao, Kanishka and Pertsch, Karl and Mordatch, Igor and Michalewski, Henryk and Lu, Yao and Levine, Sergey and Lee, Lisa and Lee, Tsang-Wei Edward and Leal, Isabel and Kuang, Yuheng and Kalashnikov, Dmitry and Julian, Ryan and Joshi, Nikhil J. and Irpan, Alex and Ichter, Brian and Hsu, Jasmine and Herzog, Alexander and Hausman, Karol and Gopalakrishnan, Keerthana and Fu, Chuyuan and Florence, Pete and Finn, Chelsea and Dubey, Kumar Avinava and Driess, Danny and Ding, Tianli and Choromanski, Krzysztof Marcin and Chen, Xi and Chebotar, Yevgen and Carbajal, Justice and Brown, Noah and Brohan, Anthony and Arenas, Montserrat Gonzalez and Han, Kehang},
  title     = {{RT-2}: Vision-Language-Action Models Transfer Web Knowledge to Robotic Control},
  booktitle = {Proceedings of the 7th Conference on Robot Learning},
  series    = {Proceedings of Machine Learning Research},
  volume    = {229},
  pages     = {2165--2183},
  year      = {2023},
  publisher = {PMLR},
  url       = {https://proceedings.mlr.press/v229/zitkovich23a.html}
}

@inproceedings{hao2024heteromorpheus,
  author  = {Hao, Yifan and Yang, Yang and Song, Junru and Peng, Wei and Zhou, Weien and Jiang, Tingsong and Yao, Wen},
  title   = {HeteroMorpheus: Universal Control Based on Morphological Heterogeneity Modeling},
  booktitle = {2024 International Joint Conference on Neural Networks (IJCNN)},
  year    = {2024},
  pages   = {1--8},
  doi     = {10.1109/IJCNN60899.2024.10651162}
}

@article{Ha2018WorldM,
  title={World Models},
  author={Ha, David and Schmidhuber, J{\"u}rgen},
  journal={arXiv preprint arXiv:1803.10122},
  year={2018},
  url={https://arxiv.org/abs/1803.10122}
}

@inproceedings{o2024open,
  title={Open {X}-Embodiment: Robotic Learning Datasets and {RT-X} Models},
  author={{Open X-Embodiment Collaboration} and O'Neill, Abby and Rehman, Abdul and Gupta, Abhinav and Maddukuri, Abhiram and Gupta, Abhishek and Padalkar, Abhishek and Lee, Abraham and Pooley, Acorn and Gupta, Agrim and others},
  booktitle={2024 IEEE International Conference on Robotics and Automation (ICRA)},
  pages={6892--6903},
  year={2024},
  publisher={IEEE},
  eprint={2310.08864},
  archivePrefix={arXiv},
  primaryClass={cs.RO},
  url={https://arxiv.org/abs/2310.08864}
}

@inproceedings{kim2025openvla,
  author    = {Kim, Moo Jin and Pertsch, Karl and Karamcheti, Siddharth and Xiao, Ted and Balakrishna, Ashwin and Nair, Suraj and Rafailov, Rafael and Foster, Ethan P. and Sanketi, Pannag R. and Vuong, Quan and Kollar, Thomas and Burchfiel, Benjamin and Tedrake, Russ and Sadigh, Dorsa and Levine, Sergey and Liang, Percy and Finn, Chelsea},
  title     = {{OpenVLA}: An Open-Source Vision-Language-Action Model},
  booktitle = {Proceedings of the 8th Conference on Robot Learning},
  series    = {Proceedings of Machine Learning Research},
  volume    = {270},
  pages     = {2679--2713},
  year      = {2025},
  publisher = {PMLR},
  url       = {https://proceedings.mlr.press/v270/kim25c.html}
}

@article{assran2025vjepa2,
  title   = {{V-JEPA 2}: Self-Supervised Video Models Enable Understanding, Prediction and Planning},
  author  = {Assran, Mahmoud and Duval, Quentin and Misra, Ishan and Bojanowski, Piotr and Vincent, Pascal and Rabbat, Michael and LeCun, Yann and Ballas, Nicolas and others},
  journal = {arXiv preprint arXiv:2506.09985},
  year    = {2025}
}

@article{cen2025worldvla,
  title   = {{WorldVLA}: Towards Autoregressive Action World Model},
  author  = {Cen, Jiazheng and Zhang, Yunjie and Chen, Kaifeng and Guo, Yujie and Zhou, Jiaming and Zhang, Yilang and Wang, Xinggang and Liu, Ziwei},
  journal = {arXiv preprint arXiv:2506.21539},
  year    = {2025}
}

@article{butterfield2024mihgnn,
  title   = {{MI-HGNN}: Morphology-Informed Heterogeneous Graph Neural Network for Legged Robot Contact Perception},
  author  = {Butterfield, Daniel and Garimella, Sandilya Sai and Cheng, Nai-Jen and Gan, Lu},
  journal = {arXiv preprint arXiv:2409.11146},
  year    = {2024}
}

@article{luo2025gcnt,
  title   = {{GCNT}: Graph-Based Transformer Policies for Morphology-Agnostic Reinforcement Learning},
  author  = {Luo, Yingbo and Yao, Meibao and Xiao, Xueming},
  journal = {arXiv preprint arXiv:2505.15211},
  year    = {2025}
}

@inproceedings{Black20240AV,
  author    = {Black, Kevin and Brown, Noah and Driess, Danny and Esmail, Adnan and Equi, Michael Robert and Finn, Chelsea and Fusai, Niccolo and Groom, Lachy and Hausman, Karol and Ichter, Brian and Jakubczak, Szymon and Jones, Tim and Ke, Liyiming and Levine, Sergey and Li-Bell, Adrian and Mothukuri, Mohith and Nair, Suraj and Pertsch, Karl and Shi, Lucy Xiaoyang and Smith, Laura and Tanner, James and Vuong, Quan and Walling, Anna and Wang, Haohuan and Zhilinsky, Ury},
  title     = {{$\pi_0$}: A Vision-Language-Action Flow Model for General Robot Control},
  booktitle = {Proceedings of Robotics: Science and Systems},
  year      = {2025},
  address   = {Los Angeles, CA, USA},
  month     = jun,
  doi       = {10.15607/RSS.2025.XXI.010},
  url       = {https://doi.org/10.15607/RSS.2025.XXI.010}
}

@inproceedings{Pertsch2025FASTEA,
  author    = {Pertsch, Karl and Stachowicz, Kyle and Ichter, Brian and Driess, Danny and Nair, Suraj and Vuong, Quan and Mees, Oier and Finn, Chelsea and Levine, Sergey},
  title     = {{FAST}: Efficient Action Tokenization for Vision-Language-Action Models},
  booktitle = {Proceedings of Robotics: Science and Systems},
  year      = {2025},
  address   = {Los Angeles, CA, USA},
  month     = jun,
  doi       = {10.15607/RSS.2025.XXI.012},
  url       = {https://doi.org/10.15607/RSS.2025.XXI.012}
}

@article{Intelligence202505AV,
  title   = {$\pi$0.5: a Vision-Language-Action Model with Open-World Generalization},
  author  = {Physical Intelligence and Black, Kevin and Brown, Noah and Darpinian, James and Dhabalia, Karan and Driess, Danny and others},
  journal = {arXiv preprint arXiv:2504.16054},
  year    = {2025}
}

@article{Agarwal2025CosmosWF,
  title   = {Cosmos World Foundation Model Platform for Physical AI},
  author  = {Agarwal, Niket and Ali, Arslan and Bala, Maciej and Balaji, Yogesh and Barker, Erik and others},
  journal = {arXiv preprint arXiv:2501.03575},
  year    = {2025}
}

@article{bjorck2025gr00t,
  title   = {{Gr00t N1}: An Open Foundation Model for Generalist Humanoid Robots},
  author  = {Bjorck, Johan and Casta{\~n}eda, Fernando and Cherniadev, Nikita and Da, Xingye and Ding, Runyu and Fan, Linxi and Fang, Yu and Fox, Dieter and Hu, Fengyuan and Huang, Spencer and others},
  journal = {arXiv preprint arXiv:2503.14734},
  year    = {2025}
}

@article{zheng2025x,
  title   = {{X-VLA}: Soft-Prompted Transformer as Scalable Cross-Embodiment Vision-Language-Action Model},
  author  = {Zheng, Jinliang and Li, Jianxiong and Wang, Zhihao and Liu, Dongxiu and Kang, Xirui and Feng, Yuchun and Zheng, Yinan and Zou, Jiayin and Chen, Yilun and Zeng, Jia and others},
  journal = {arXiv preprint arXiv:2510.10274},
  year    = {2025}
}

@article{robovlms,
  title   = {What matters in building vision--language--action models for generalist robots},
  author  = {Li, Xinghang and Li, Peiyan and Qian, Long and Liu, Minghuan and Wang, Dong and Liu, Jirong and Kang, Bingyi and Ma, Xiao and Wang, Xinlong and Guo, Di and Kong, Tao and Zhang, Hanbo and Liu, Huaping},
  journal = {Nature Machine Intelligence},
  volume  = {8},
  pages   = {158--172},
  year    = {2026},
  doi     = {10.1038/s42256-025-01168-7}
}

@article{beingh052026,
  title         = {Being-H0.5: Scaling Human-Centric Robot Learning for Cross-Embodiment Generalization},
  author        = {Luo, Hao and Wang, Ye and Zhang, Wanpeng and Zheng, Sipeng and Xi, Ziheng and Xu, Chaoyi and Xu, Haiweng and Yuan, Haoqi and Zhang, Chi and Wang, Yiqing and Feng, Yicheng and Lu, Zongqing},
  journal       = {arXiv preprint arXiv:2601.12993},
  year          = {2026},
  eprint        = {2601.12993},
  archivePrefix = {arXiv},
  primaryClass  = {cs.RO}
}

@article{xdiffvla2026,
  title         = {X-DiffVLA: X-Embodied Diffusion Action Heads for Vision-Language-Action Models},
  author        = {Li, Boyu and Xu, Chaoyi and Yuan, Haoqi and Xu, Xinrun and Karlsson, Borje F. and Li, Haoran and Lu, Zongqing and Zhao, Dongbin},
  journal       = {arXiv preprint arXiv:2605.25044},
  year          = {2026},
  eprint        = {2605.25044},
  archivePrefix = {arXiv},
  primaryClass  = {cs.RO}
}

@article{actionprior2026,
  title         = {Learning Action Priors for Cross-embodiment Robot Manipulation},
  author        = {Jing, Dong and Zhang, Tianqi and Liu, Jiaqi and Zhao, Jinman and Sun, Zelong and Li, Erran Li and Lu, Zhiwu and Ding, Mingyu},
  journal       = {arXiv preprint arXiv:2606.26095},
  year          = {2026},
  eprint        = {2606.26095},
  archivePrefix = {arXiv},
  primaryClass  = {cs.RO}
}

@article{motif2026,
  title         = {MOTIF: Learning Action Motifs for Few-shot Cross-Embodiment Transfer},
  author        = {Zhi, Heng and Tan, Wentao and Zhu, Lei and Li, Fengling and Li, Jingjing and Yang, Guoli and Shen, Heng Tao},
  journal       = {arXiv preprint arXiv:2602.13764},
  year          = {2026},
  eprint        = {2602.13764},
  archivePrefix = {arXiv},
  primaryClass  = {cs.RO}
}

@article{morphologytransformer2026,
  title         = {Embedding Morphology into Transformers for Cross-Robot Policy Learning},
  author        = {Suzuki, Kei and Liu, Jing and Wang, Ye and Hori, Chiori and Brand, Matthew and Romeres, Diego and Koike-Akino, Toshiaki},
  journal       = {arXiv preprint arXiv:2603.00182},
  year          = {2026},
  eprint        = {2603.00182},
  archivePrefix = {arXiv},
  primaryClass  = {cs.RO}
}

@article{xmorph2026,
  title         = {X-Morph: Human Motion Priors for Scalable Robot Learning Across Morphologies},
  author        = {Sharma, Ritwik and Sood, Shivam and Jain, Arhaan and Kesavamoorthi, Shyam Charan and He, Chengyang and Sartoretti, Guillaume Adrien},
  journal       = {arXiv preprint arXiv:2606.30290},
  year          = {2026},
  eprint        = {2606.30290},
  archivePrefix = {arXiv},
  primaryClass  = {cs.RO}
}

@article{zha2026lap,
  title         = {{LAP}: Language-Action Pre-Training Enables Zero-Shot Cross-Embodiment Transfer},
  author        = {Zha, Lihan and Hancock, Asher J. and Zhang, Mingtong and Yin, Tenny and Huang, Yixuan and Shah, Dhruv and Ren, Allen Z. and Majumdar, Anirudha},
  journal       = {arXiv preprint arXiv:2602.10556},
  year          = {2026},
  eprint        = {2602.10556},
  archivePrefix = {arXiv},
  primaryClass  = {cs.RO},
  url           = {https://arxiv.org/abs/2602.10556}
}

@article{liu2026rdt2,
  title         = {{RDT2}: Exploring the Scaling Limit of {UMI} Data Towards Zero-Shot Cross-Embodiment Generalization},
  author        = {Liu, Songming and Li, Bangguo and Ma, Kai and Wu, Lingxuan and Tan, Hengkai and Ouyang, Xiao and Su, Hang and Zhu, Jun},
  journal       = {arXiv preprint arXiv:2602.03310},
  year          = {2026},
  eprint        = {2602.03310},
  archivePrefix = {arXiv},
  primaryClass  = {cs.RO},
  url           = {https://arxiv.org/abs/2602.03310}
}

@article{piseno2026cloak,
  title         = {Cloak: Zero-Shot Cross-Embodiment Manipulation by Masking the End-Effector from the {VLA}},
  author        = {Piseno, Michael and Tevet, Guy and Liu, C. Karen},
  journal       = {arXiv preprint arXiv:2606.22836},
  year          = {2026},
  eprint        = {2606.22836},
  archivePrefix = {arXiv},
  primaryClass  = {cs.RO},
  url           = {https://arxiv.org/abs/2606.22836}
}

@article{wang2026kite,
  title         = {{KITE}: Decoupling Kinematics and Interaction for Zero-Shot Cross-Embodiment Manipulation},
  author        = {Wang, Qianxu and Fang, Kuan},
  journal       = {arXiv preprint arXiv:2606.22113},
  year          = {2026},
  eprint        = {2606.22113},
  archivePrefix = {arXiv},
  primaryClass  = {cs.RO},
  url           = {https://arxiv.org/abs/2606.22113}
}
\end{document}